\documentclass[journal]{IEEEtran}
\usepackage{cite}
\usepackage{amsmath,amssymb}
\usepackage{bbold}
\usepackage{graphicx}
\usepackage{booktabs}
\usepackage{multirow}
\usepackage{xcolor}
\usepackage{tikz}
\usetikzlibrary{arrows.meta,positioning,fit,backgrounds,calc,shapes.geometric}
\usepackage{algorithm}
\usepackage{algpseudocode}
\usepackage[hidelinks]{hyperref}

\newtheorem{proposition}{Proposition}

\newcommand{\VR}{V+TacRGB}
\newcommand{\VF}{V+TacFF}
\newcommand{\VRF}{V+TacRGB+TacFF}

\begin{document}

\title{Feel2Improve: Understanding RL Refinement of Visuotactile Diffusion Policies}

\author{Temitope~Ibrahim~Amosa, Md~Rakibul~Islam~Prince, Quan~Khanh~Luu$^{\ast}$, and Yu~She$^{\ast}$%
\thanks{This work has been submitted to the IEEE for possible publication. Copyright may be transferred without notice, after which this version may no longer be accessible.}%
\thanks{T.~I.~Amosa and Y.~She are with the Edwardson School of Industrial Engineering, Purdue University, West Lafayette, IN 47907, USA (e-mail: tamosa@purdue.edu; shey@purdue.edu). M.~R.~I.~Prince is with the Elmore Family School of Electrical and Computer Engineering, Purdue University, West Lafayette, IN 47907, USA (e-mail: prince26@purdue.edu). Q.~K.~Luu is with the Department of Electrical and Computer Engineering, University of Nebraska--Lincoln, Lincoln, NE 68588, USA (e-mail: qluu3@unl.edu).}%
\thanks{$^{\ast}$Corresponding authors: Quan Khanh Luu and Yu She.}}

\markboth{Preprint}%
{Amosa \MakeLowercase{\textit{et al.}}: Feel2Improve: Understanding RL Refinement of Visuotactile Diffusion Policies}

\maketitle

\begin{abstract}
Vision-based tactile sensors provide rich contact information, yet imitation-learned visuotactile policies may underutilize it in vision-dominant assembly tasks. We investigate whether reinforcement learning (RL) refinement improves tactile feedback utilization and how tactile \emph{representations}---raw tactile images (TacRGB) and contact force fields (TacFF) from a single GelSight-type sensor---affect manipulation performance. We refine pretrained diffusion policies across seven contact-rich tasks using online Diffusion Policy Policy Optimization (DPPO) and, independently, offline Implicit Diffusion Q-Learning (IDQL), under four sensing configurations. Online refinement improves all configurations, with mean final success over seven tasks of 70\% with vision alone, 91\% with TacRGB, and 82\% with TacFF, and 97\% with both (on four tasks). Representation effectiveness is task-dependent: force fields benefit force-regulated insertion and screwing, while tactile images better support surface-property perception and in-hand geometric reasoning. However, RL cannot compensate for missing sensory information, as vision-only ball sorting remains below 50\%. Offline IDQL improves mean insertion success from 39\% to 69--71\% with touch. Real-world experiments using a GelSight Mini further demonstrate this benefit, increasing mean success across three tasks from 42\% with vision alone to 94\% with fused touch. These findings provide empirical guidelines for tactile representation and sensing design in learning-enabled robotic manipulation.
\end{abstract}


\section{Introduction}
\IEEEPARstart{C}{ontact-rich} manipulation remains a core challenge for learning-enabled mechatronic systems. While cameras capture global scene geometry, they fail to resolve fine contact dynamics once surfaces engage, particularly when occluded by the end-effector or degraded by varying illumination~\cite{yamaguchi2019recent, chen2022visuo, zhang2026contactworld}. Vision-based tactile sensors (such as GelSight~\cite{yuan2017gelsight} and TacTip~\cite{wardcherrier2018tactip}) close this gap by imaging the deformation of an elastomer at the fingertip, from which contact geometry, shear, and normal force can be inferred~\cite{akinola2025tacsl}. From a mechatronics standpoint, such a sensor is a transducer whose output can reach the controller as the raw tactile image or as a processed contact force field; which form a learned controller should receive is rarely studied systematically.

Imitation learning with action-chunking and diffusion policies~\cite{zhao2023act,chi2023diffusion} is a standard way to acquire manipulation skills, and several works add tactile inputs~\cite{xue2025rdp,li2022see}. The ManiFeel benchmark~\cite{luu2025manifeel} found that tactile feedback helped under degraded vision but gave negligible gains, or even lowered success, on vision-dominant tasks such as USB insertion, plug insertion, and gear assembly. Either the tactile signal carries little extra information there, or behavior cloning from a few dozen demonstrations fails to exploit it. Reinforcement learning (RL) fine-tuning can tell these apart: a policy that improves through its own interaction can learn to use any observation channel that predicts reward.

Recent algorithms such as DPPO~\cite{ren2025dppo} and IDQL~\cite{hansen2023idql} make online and offline RL refinement of diffusion policies practical, but they were evaluated almost entirely with state or camera observations, while visuotactile RL~\cite{lee2020making,hansen2022visuotactile,dong2021tactilerl} has typically trained from scratch with a single tactile representation.

This paper studies RL refinement of pre-trained visuotactile diffusion policies in TacSL~\cite{akinola2025tacsl} on seven ManiFeel-based tasks~\cite{luu2025manifeel} under four sensing configurations: vision only, vision with tactile images (TacRGB), vision with contact force fields (TacFF), and vision with both. Our contributions are:
\begin{enumerate}
\item \emph{A refinement benchmark} for online (DPPO) and offline (IDQL) refinement of visuotactile diffusion policies on insertion, screwing, assembly, sorting, occluded search, and in-hand reorientation.
\item \emph{Evidence that refinement unlocks touch:} after online refinement, tactile policies beat vision-only ones on every task, including insertion tasks where touch gave little benefit under imitation.
\item \emph{A task--representation map:} force fields suit force-regulated tasks, tactile images suit tasks that depend on surface properties or in-hand geometry, and RL cannot compensate for missing information.
\item \emph{Real-world validation and guidelines:} IDQL-refined policies on a physical arm with a GelSight Mini sensor on three tasks, and sensing-design guidelines for learning-enabled grippers.
\end{enumerate}

\section{Related Work}
\emph{Tactile sensing and simulation.} GelSight~\cite{yuan2017gelsight} recovers 3D contact geometry via photometric stereo and estimates shear and normal force from marker motion~\cite{yuan2015shear}, enabling a sensor to yield both dense tactile images and marker-based force fields. Simulators such as TACTO~\cite{wang2022tacto}, Tactile Gym~\cite{church2022tactile}, and Taxim~\cite{si2022taxim} made tactile policy learning practical; TacSL~\cite{akinola2025tacsl} renders tactile images and normal/shear force fields of the same contact in GPU-parallel Isaac Gym~\cite{makoviychuk2021isaac}, which enables the controlled comparison at the core of our study.

\emph{Visuotactile policy learning.} Touch has improved grasping~\cite{calandra2018feeling}, RL insertion~\cite{lee2020making,hansen2022visuotactile}, and imitation-learned manipulation~\cite{li2022see,huang2024vitac,xue2025rdp}. Tactile inputs have been raw images~\cite{hansen2022visuotactile,luu2025manifeel}, tactile flow~\cite{dong2021tactilerl}, force arrays~\cite{huang2024vitac}, or pre-trained embeddings~\cite{zhao2024t3,higuera2024sparsh}, but few studies compare representations directly~\cite{dong2021tactilerl,saka2026contact}. ManiFeel~\cite{luu2025manifeel} benchmarked supervised visuotactile learning and found little benefit of touch on vision-dominant assembly, leaving reward-driven learning and fused image--force-field inputs unexplored.

\emph{RL for assembly and diffusion-policy refinement.} Simulation-trained RL assembly policies transfer to real robots~\cite{narang2022factory,tang2023industreal}, and tactile RL has addressed insertion~\cite{dong2021tactilerl,zhao2026pooh}, typically from scratch. Diffusion policies~\cite{chi2023diffusion} are bounded by their demonstrations: DPPO~\cite{ren2025dppo} applies PPO~\cite{schulman2017ppo} through the denoising chain, residual RL~\cite{ankile2024residual} and noise steering~\cite{wagenmaker2025dsrl} adapt a frozen policy, and IDQL~\cite{hansen2023idql} re-weights diffusion samples with implicit Q-learning critics~\cite{kostrikov2022iql}. These were evaluated with state or camera observations; to our knowledge, this is the first systematic study of how the tactile representation interacts with online and offline refinement of diffusion policies.

\section{Problem Setup and Method}
\begin{figure*}[t]
\centering
\resizebox{\textwidth}{!}{\begin{tikzpicture}[
  x=1cm, y=1cm,
  font=\sffamily\footnotesize,
  >={Stealth[length=2.2mm,width=1.8mm]},
  panel/.style={rounded corners=6pt, draw=#1!45, fill=#1!4, line width=0.7pt},
  head/.style={rounded corners=4pt, fill=#1, text=white, font=\sffamily\bfseries\small, inner sep=3pt, minimum height=0.52cm},
  img/.style={draw=black!30, line width=0.4pt, inner sep=0pt},
  enc/.style={trapezium, trapezium angle=70, shape border rotate=270, draw=#1!80!black, fill=#1!16, line width=0.6pt, minimum height=0.42cm, minimum width=0.42cm, inner sep=0.5pt, font=\sffamily\scriptsize\bfseries, text=#1!60!black},
  blk/.style={rounded corners=3pt, draw=#1!70!black, fill=white, line width=0.6pt, align=center, inner sep=3pt, font=\sffamily\scriptsize},
  flow/.style={->, line width=0.9pt, draw=black!60},
  lab/.style={font=\sffamily\scriptsize, text=black!75, align=center},
  tag/.style={rounded corners=5pt, fill=#1, text=white, font=\sffamily\scriptsize\bfseries, inner xsep=5pt, inner ysep=2.2pt},
  badge/.style={circle, fill=white, text=#1, font=\sffamily\bfseries\scriptsize, inner sep=0pt, minimum size=0.36cm},
]
\definecolor{cV}{HTML}{3B6FD8}
\definecolor{cR}{HTML}{2E9E4F}
\definecolor{cF}{HTML}{D93A3A}
\definecolor{cRF}{HTML}{9C5A2E}
\definecolor{cP}{HTML}{5B6472}
\definecolor{cOn}{HTML}{0F766E}
\definecolor{cOff}{HTML}{7C3AED}
\definecolor{cDP}{HTML}{D97706}
\definecolor{cRL}{HTML}{334155}
\colorlet{P1fill}{cP!4}

\def\H{5.25}      % panel height
\def\T{0.0}      % panel top

\node[panel=cP, minimum width=3.7cm, minimum height=\H cm, anchor=north west] (P1) at (0,\T) {};
\node[head=cP, anchor=north, minimum width=3.7cm] at (P1.north) {\hspace{0.35cm}Sensing};

\def\th{0.92}
\node[img] (iw) at (2.95,-1.12) {\includegraphics[width=\th cm,height=\th cm]{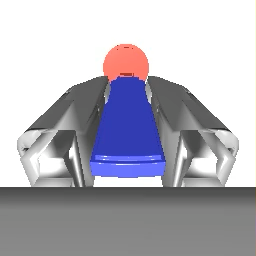}};
  \draw[cV, line width=1.8pt] (iw.north west) -- (iw.south west);
  \node[anchor=south east, font=\sffamily\scriptsize\bfseries, text=cV!80!black, inner sep=1pt] at ($(iw.west)+(-0.3,0.02)$) {Camera};
  \node[anchor=north east, font=\sffamily\tiny, text=black!60, inner sep=1pt, align=right] at ($(iw.west)+(-0.3,-0.02)$) {RGB image};
\node[img] (ir) at (2.95,-2.2) {\includegraphics[width=\th cm,height=\th cm]{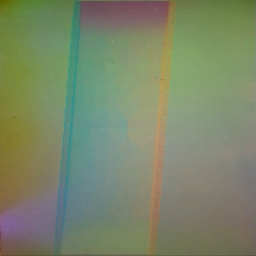}};
  \draw[cR, line width=1.8pt] (ir.north west) -- (ir.south west);
  \node[anchor=south east, font=\sffamily\scriptsize\bfseries, text=cR!80!black, inner sep=1pt] at ($(ir.west)+(-0.3,0.02)$) {TacRGB};
  \node[anchor=north east, font=\sffamily\tiny, text=black!60, inner sep=1pt, align=right] at ($(ir.west)+(-0.3,-0.02)$) {tactile image};
\node[img] (if) at (2.95,-3.55) {\includegraphics[width=\th cm,height=\th cm]{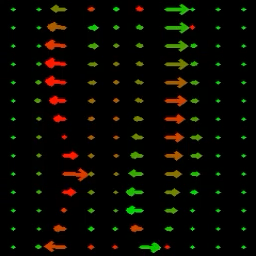}};
  \draw[cF, line width=1.8pt] (if.north west) -- (if.south west);
  \node[anchor=south east, font=\sffamily\scriptsize\bfseries, text=cF!80!black, inner sep=1pt] at ($(if.west)+(-0.3,0.02)$) {TacFF};
  \node[anchor=north east, font=\sffamily\tiny, text=black!60, inner sep=1pt, align=right] at ($(if.west)+(-0.3,-0.02)$) {force field};
\node[img, minimum width=\th cm, minimum height=0.55cm, fill=white, font=\sffamily\scriptsize] (ip) at (2.95,-4.5) {$\mathbf{q}\in\mathbb{R}^7$};
\draw[cP, line width=1.8pt] (ip.north west) -- (ip.south west);
\node[anchor=south east, font=\sffamily\scriptsize\bfseries, text=cP!90!black, inner sep=1pt] at ($(ip.west)+(-0.3,0.02)$) {Proprio.};
\node[anchor=north east, font=\sffamily\tiny, text=black!60, inner sep=1pt] at ($(ip.west)+(-0.3,-0.02)$) {EE pose};
\draw[cRF!80!black, line width=0.7pt, rounded corners=2pt] ($(ir.north west)+(-0.1,0)$) -- ++(-0.1,0) |- ($(if.south west)+(-0.1,0)$);
\node[font=\sffamily\tiny\bfseries, text=cRF!80!black, inner sep=0pt] at ($(ir.south)!0.5!(if.north)$) {same contact};

\node[panel=cDP, minimum width=5.75cm, minimum height=\H cm, anchor=north west] (P2) at (3.95,\T) {};
\node[head=cDP, anchor=north, minimum width=5.75cm] at (P2.north) {\hspace{0.35cm}Diffusion policy pre-training};

\foreach \e/\c/\y in {eV/cV/-1.12, eR/cR/-2.2, eF/cF/-3.55, eP/cP/-4.5} \node[enc=\c] (\e) at (4.75,\y) {$\phi$};
\foreach \n/\e/\c in {iw/eV/cV, ir/eR/cR, if/eF/cF, ip/eP/cP} \draw[flow, draw=\c] (\n.east) ++(0.5,0) -- (\e.west);
\foreach \n/\c in {iw/cV, ir/cR, if/cF, ip/cP} \draw[line width=0.9pt, draw=\c] (\n.east) -- ++(0.5,0);

\foreach \c/\k in {cV/0, cR/1, cF/2, cP/3}
  \node[draw=\c!80!black, fill=\c!35, minimum width=0.26cm, minimum height=0.42cm, inner sep=0pt, line width=0.5pt] (tk\k) at (5.85,-2.05-\k*0.42) {};
\node[lab, below=1pt of tk3] {$\mathbf{o}_t$};
\foreach \e/\k in {eV/0, eR/1, eF/2, eP/3} \draw[line width=0.6pt, draw=black!45] (\e.east) to[out=0,in=180] (tk\k.west);

\node[rounded corners=4pt, draw=cDP!70!black, fill=cDP!10, line width=0.6pt, minimum width=3.05cm, minimum height=2.6cm] (den) at (8.0,-2.65) {};
\node[font=\sffamily\scriptsize\bfseries, text=cDP!55!black, anchor=north, inner sep=2pt] at (den.north) {Denoiser $\epsilon_\theta(\mathbf{a}^k,k,\mathbf{o}_t)$};
\begin{scope}[shift={(6.62,-3.0)}]
  \foreach \x/\amp/\lbl in {0.0/0.34/K, 0.98/0.15/k, 1.96/0.0/0} {
    \draw[black!20, line width=0.3pt, fill=white] (\x,-0.4) rectangle (\x+0.8,0.85);
    \foreach \gy in {-0.15,0.25,0.65} \draw[black!8, line width=0.2pt] (\x,\gy) -- (\x+0.8,\gy);
    \draw[cDP!85!black, line width=0.95pt, smooth, samples=16, domain=0:0.72, variable=\t]
      plot ({\x+0.04+\t},{0.2+0.32*sin(deg(\t*4.2))+\amp*sin(deg(\t*37))*cos(deg(\t*19))});
    \fill[cDP!85!black] ({\x+0.76},{0.2+0.32*sin(deg(0.72*4.2))+\amp*sin(deg(0.72*37))*cos(deg(0.72*19))}) circle (0.035);
    \node[lab, font=\sffamily\scriptsize] at (\x+0.4,-0.6) {$\mathbf{a}^{\lbl}$};
  }
  \foreach \x in {0.8, 1.78} \draw[-{Stealth[length=1.5mm,width=1.3mm]}, black!55, line width=0.7pt] (\x+0.02,0.2) -- (\x+0.16,0.2);
\end{scope}
\draw[flow] (5.99,-2.68) -- (den.west);

\node[tag=cDP, anchor=south] (bc) at ($(P2.south)+(0.6,0.16)$) {behavior cloning (DDPM) on demos};

\node[panel=cRL, minimum width=8.2cm, minimum height=\H cm, anchor=north west] (P3) at (9.95,\T) {};
\node[head=cRL, anchor=north, minimum width=8.2cm] at (P3.north) {\hspace{0.35cm}RL refinement \,{\sffamily\mdseries\scriptsize(two independent routes)}};

\node[rounded corners=4pt, draw=cOn!70, fill=cOn!6, line width=0.6pt, minimum width=7.55cm, minimum height=1.95cm, anchor=north west] (on) at (10.55,-0.9) {};
\node[tag=cOn, anchor=north west] at ($(on.north west)+(0.08,-0.08)$) {Online \textbullet\ DPPO \textbullet\ simulation};
\foreach \k/\c/\r in {0/0/0,1/1/0,2/2/0,3/0/1,4/1/1,5/2/1}
  \node[img, anchor=north west] at ($(on.north west)+(0.15+\c*0.56,-0.48-\r*0.56)$) {\includegraphics[width=0.5cm]{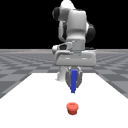}};
\node[lab, font=\sffamily\tiny, anchor=north west] at ($(on.north west)+(0.12,-1.58)$) {$N{=}100$ TacSL envs};
\node[blk=cOn, minimum width=1.5cm, minimum height=0.9cm] (rw) at ($(on.north west)+(3.05,-1.02)$) {rollouts\\sparse $r_t$};
\node[blk=cOn, minimum width=2.35cm, minimum height=0.9cm] (ppo) at ($(on.north west)+(5.95,-1.02)$) {PPO through last $K'$\\denoising steps};
\draw[flow, draw=cOn] ($(on.north west)+(2.05,-1.02)$) -- (rw.west);
\draw[flow, draw=cOn] (rw.east) -- (ppo.west);

\node[rounded corners=4pt, draw=cOff!70, fill=cOff!5, line width=0.6pt, minimum width=7.55cm, minimum height=2.05cm, anchor=north west] (off) at (10.55,-3.0) {};
\node[tag=cOff, anchor=north west] at ($(off.north west)+(0.08,-0.08)$) {Offline \textbullet\ IDQL \textbullet\ simulation};
\node[cylinder, shape border rotate=90, aspect=0.25, draw=cOff!80!black, fill=cOff!14, minimum width=0.8cm, minimum height=0.78cm, line width=0.6pt, font=\sffamily\scriptsize] (db) at ($(off.north west)+(0.6,-1.12)$) {$\mathcal{D}$};
\node[lab, font=\sffamily\tiny, below=0pt of db] {fixed data};
\node[blk=cOff, minimum width=1.55cm, minimum height=0.9cm] (crit) at ($(off.north west)+(2.25,-1.12)$) {critics\\$Q_\phi,\,V_\psi$};
\node[blk=cOff, minimum width=1.65cm, minimum height=0.9cm] (sel) at ($(off.north west)+(4.15,-1.12)$) {re-weight $M$\\samples};
\draw[flow, draw=cOff] (db.east) -- (crit.west);
\draw[flow, draw=cOff] (crit.east) -- (sel.west);
\node[img, anchor=west] (o0) at ($(off.north west)+(5.55,-1.12)$) {\includegraphics[width=1.2cm]{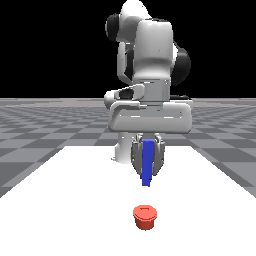}};
\draw[flow, draw=cOff] (sel.east) -- (o0.west);
\node[lab, font=\sffamily\tiny, anchor=west, align=left] at ($(o0.east)+(0.05,0)$) {refined\\policy};

\node[circle, draw=black!55, fill=white, line width=0.7pt, inner sep=0pt, minimum size=0.48cm, font=\sffamily\tiny\bfseries, text=black!70] (j) at (10.25,-2.65) {OR};
\draw[flow, line width=1.1pt] (den.east) -- (j.west);
\draw[flow, line width=1.1pt, draw=cOn] (j.north) |- ($(on.west)+(0,-0.12)$);
\draw[flow, line width=1.1pt, draw=cOff] (j.south) |- ($(off.west)+(0,0.05)$);
\draw[->, line width=1.1pt, draw=cOn, rounded corners=6pt] (ppo.east) -- ++(0.22,0) |- (12.0,-0.75) -| ($(den.north)+(0.9,0)$);
\node[font=\sffamily\scriptsize\bfseries, text=cOn, fill=white, inner sep=1.5pt] at (11.6,-0.75) {update $\theta$};

\foreach \x/\n/\c in {0/1/cP, 3.95/2/cDP, 9.95/3/cRL} \node[badge=\c] at (\x+0.32,-0.26) {\n};

\node[anchor=west, font=\sffamily\scriptsize\bfseries, text=black!75] (cfg) at (0.05,-5.62) {Sensing configurations:};
\node[tag=cV, right=5pt of cfg] (c1) {V\; (camera + proprio.)};
\node[tag=cR, right=5pt of c1] (c2) {V + TacRGB};
\node[tag=cF, right=5pt of c2] (c3) {V + TacFF};
\node[tag=cRF, right=5pt of c3] (c4) {V + TacRGB + TacFF};
\end{tikzpicture}}
\caption{Overview of Feel2Improve. (1)~A GelSight-type sensor provides two tactile representations of the same contact, the tactile image (TacRGB) and the contact force field (TacFF), alongside a camera image and proprioception. (2)~Each modality is encoded separately, and the concatenated embedding $\mathbf{o}_t$ conditions a diffusion policy pre-trained by behavior cloning on ManiFeel demonstrations, one policy per task and sensing configuration. (3)~The policy is then refined by one of two independent routes: online with DPPO in GPU-parallel TacSL environments or offline with IDQL, which re-weights diffusion samples with learned critics and is also validated on a real robot. Colors denote the four sensing configurations.}
\label{fig:overview}
\end{figure*}

\subsection{Problem Formulation}
We model each task as a partially observable Markov decision process $(\mathcal{S},\mathcal{A},\mathcal{O},P,r,\gamma)$. The state $s\in\mathcal{S}$ contains the poses and velocities of the robot and objects and the contact state, none of which the policy observes directly. At each control step the policy receives an observation
\begin{equation}
\mathbf{o}_t^{c}=\big(\mathbf{I}_t,\ \mathbf{p}_t,\ \boldsymbol{\tau}_t^{c}\big),
\label{eq:obs}
\end{equation}
where $\mathbf{I}_t\in\mathbb{R}^{3\times H_I\times W_I}$ is the camera image, $\mathbf{p}_t\in\mathbb{R}^7$ the end-effector pose, and $\boldsymbol{\tau}_t^{c}$ the tactile input under sensing configuration $c\in\{\text{V},\,\text{\VR},\,\text{\VF},\,\text{\VRF}\}$: empty ($\emptyset$) for V, the tactile image $\mathbf{T}^{\text{rgb}}_t\in\mathbb{R}^{3\times H_T\times W_T}$, the force field $\mathbf{T}^{\text{ff}}_t\in\mathbb{R}^{3\times N_r\times N_c}$, or both. Actions $\mathbf{a}_t\in\mathcal{A}$ are end-effector commands executed by a low-level controller, and the reward is the sparse success indicator $r_t=\mathbb{1}[\text{task solved at }t]$. The goal of refinement is to start from an imitation-pre-trained policy $\pi_0^{c}$ and find a policy that maximizes the expected return

\begin{equation}
J(\pi)=\mathbb{E}_{\pi}\Big[\textstyle\sum_{t=0}^{T}\gamma^{t} r_t\Big],
\label{eq:return}
\end{equation}
which, for sparse success rewards and $\gamma\to1$, equals the task success rate.

The sensing configuration bounds what refinement can achieve. Let $\Pi^{c}$ denote the set of policies that act on observation histories under configuration $c$, and $J^\star(c)=\sup_{\pi\in\Pi^{c}}J(\pi)$ the best achievable success rate.

\begin{proposition}
If the observation under configuration $c$ is a function of the observation under configuration $c'$, that is, $\mathbf{o}^{c}_t=g(\mathbf{o}^{c'}_t)$ for all $t$, then $J^\star(c')\ge J^\star(c)$.
\end{proposition}
\begin{IEEEproof}
Any $\pi\in\Pi^{c}$ can be executed using only $c'$ observations by first applying $g$, so $\Pi^{c}$ is contained in $\Pi^{c'}$ up to this reparameterization, and the supremum over the larger set is at least as large.
\end{IEEEproof}

Hence adding touch can never lower the attainable success rate, and fusion bounds \VR{} and \VF{} from above. The proposition says nothing about how close a learning algorithm gets to $J^\star(c)$, which is where imitation and refinement differ; conversely, when a configuration lacks the needed information, as vision does for ball sorting, $J^\star(c)$ itself is low and refinement cannot close the gap.

\subsection{Tasks and Simulation}
\begin{figure*}[t]
\centering
\includegraphics[width=\textwidth]{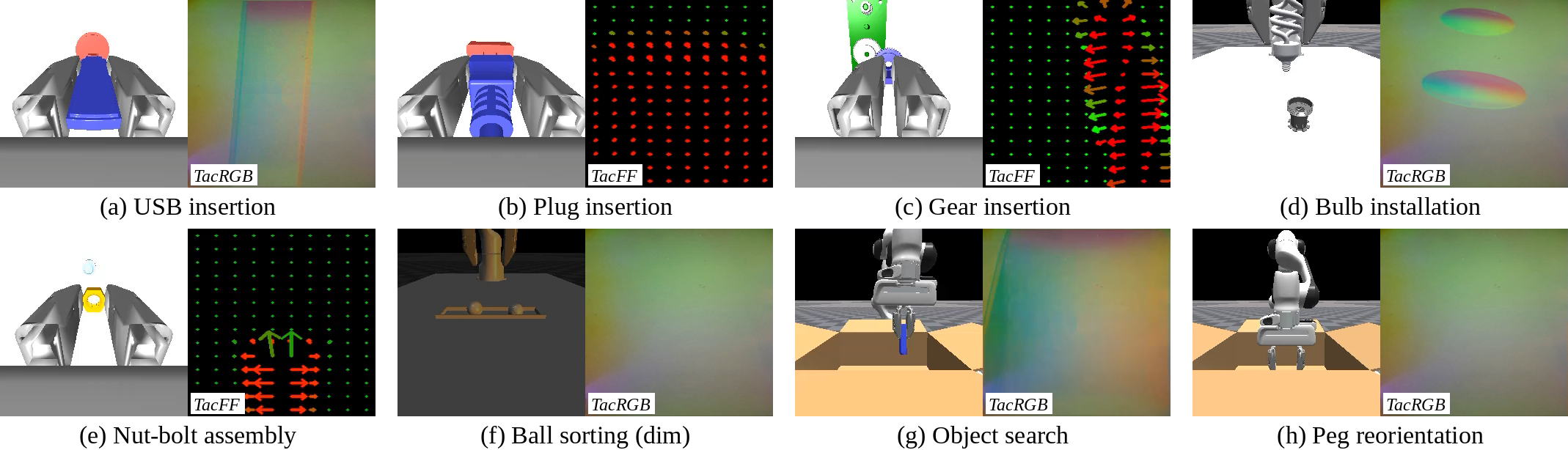}
\caption{Tasks used in this study. Each panel shows a camera view and one tactile channel (TacRGB image or TacFF force field, where arrows encode shear and color encodes normal load). Panels (a), (b), (d)--(h) are used for online refinement; panels (a)--(d) for offline refinement.}
\label{fig:tasks}
\end{figure*}

All experiments run in Isaac Gym~\cite{makoviychuk2021isaac} with TacSL~\cite{akinola2025tacsl}, using a simulated Franka Panda whose parallel gripper carries GelSight-type sensors, as in ManiFeel~\cite{luu2025manifeel} (Fig.~\ref{fig:tasks}). We group tasks by the information that limits success. In the \emph{force-regulated} tasks, the robot must align a grasped part with a randomized socket and correct small pose errors once the parts touch (USB, plug, and gear insertion), or engage a thread and rotate through several turns under axial load without cross-threading (bulb installation, nut--bolt assembly); these errors change the contact load before they change the image. In the \emph{property- and geometry-dependent} tasks, the decisive information is available only through touch: ball sorting requires picking a golf ball rather than a visually similar table-tennis ball under dim light; object search requires finding an object inside a closed container; and peg reorientation requires inserting a peg of unknown in-hand orientation inside a container that occludes the camera. Randomization ranges and success thresholds follow ManiFeel~\cite{luu2025manifeel}.

\subsection{Observations and Tactile Representations}
Every configuration receives 7-D end-effector proprioception and one RGB image (wrist camera for insertion and screwing; front camera otherwise) with spatial resolution $H_I\times W_I = 96{\times}96$. TacSL renders two outputs from the same simulated elastomer contact~\cite{akinola2025tacsl}. \emph{TacRGB} is the tactile image, which encodes indentation geometry and thus object shape and texture. \emph{TacFF} is the contact force field: one normal and two shear components on a $10{\times}14$ grid over the sensor surface, corresponding to the depth and marker-displacement signals of physical GelSight sensors. Joint TacRGB--TacFF fusion is new here; we use the left-finger sensor. Each modality has its own encoder (ResNet-18~\cite{he2016resnet} for RGB and TacRGB, as in ManiFeel), and embeddings are concatenated with proprioception to condition the policy (Fig.~\ref{fig:overview}).

\subsection{Pre-Trained Diffusion Policy}
The policy $\pi_\theta(\mathbf{a}_{t:t+H}\mid\mathbf{o}_t)$ predicts a chunk of $H$ end-effector actions by iteratively denoising Gaussian noise $\mathbf{a}^K\!\sim\!\mathcal{N}(\mathbf{0},\mathbf{I})$ through $K$ steps,
\begin{equation}
\mathbf{a}^{k-1}\sim\mathcal{N}\!\big(\mu_\theta(\mathbf{a}^{k},k,\mathbf{o}_t),\,\sigma_k^2\mathbf{I}\big),\quad k=K,\dots,1,
\label{eq:denoise}
\end{equation}
where $\mu_\theta$ is parameterized through a noise-prediction network trained with the standard DDPM objective~\cite{ho2020ddpm} on teleoperated demonstrations from ManiFeel~\cite{luu2025manifeel}. A separate policy is pre-trained for each task and sensing configuration, so that every refinement run starts from a policy that has seen exactly the observations it will be refined with.

We study two \emph{independent} refinement approaches, online (DPPO) and offline (IDQL): each starts from a pre-trained policy, and neither uses data or parameters produced by the other.

\subsection{Online Refinement with DPPO}
DPPO~\cite{ren2025dppo} embeds the denoising chain (\ref{eq:denoise}) into the environment Markov Decision Process (MDP). Each denoising step is an action in a two-level MDP whose Gaussian transition has a tractable log-likelihood, so the PPO clipped surrogate~\cite{schulman2017ppo} applies directly:
\begin{equation}
\mathcal{L}(\theta)=\mathbb{E}\Big[\min\big(\rho_{t,k}\hat{A}_t,\ \mathrm{clip}(\rho_{t,k},1-\epsilon,1+\epsilon)\hat{A}_t\big)\Big],
\label{eq:ppo}
\end{equation}
with $\rho_{t,k}=\pi_\theta(\mathbf{a}^{k-1}_t\mid\mathbf{a}^{k}_t,\mathbf{o}_t)/\pi_{\theta_{\text{old}}}(\cdot)$ and advantages $\hat{A}_t$ computed by generalized advantage estimation~\cite{schulman2016gae} from a learned value function and the environment reward, discounted additionally across denoising steps. We fine-tune only the last $K'$ denoising steps, as recommended in~\cite{ren2025dppo}. Rewards are sparse success indicators, encoders are updated jointly with the denoiser, and experience is collected from $N{=}100$ parallel environments unless stated otherwise.

\subsection{Offline Refinement with IDQL}
IDQL~\cite{hansen2023idql} learns a value function $V_\psi$ by expectile regression on $Q_\phi-V_\psi$ and a critic $Q_\phi$ by temporal-difference learning on a fixed dataset $\mathcal{D}$, as in implicit Q-learning~\cite{kostrikov2022iql}. At execution, $M$ candidate action chunks are sampled from the diffusion behavior policy and one is selected according to importance weights derived from $Q_\phi-V_\psi$~\cite{hansen2023idql}. Unlike DPPO, IDQL leaves the diffusion model as a behavior prior and moves policy improvement into the critic. The dataset $\mathcal{D}$ consists of 100 demonstrations plus policy rollouts.

\subsection{Evaluation Protocol}
During online refinement we periodically evaluate the policy on $E=50$ randomized episodes; iteration~0 is the pre-trained policy. We summarize each curve by the \emph{initial} success, the \emph{final} success (mean over the last 10\% of iterations), and the iterations until the 15-iteration moving average first reaches 80\% ($T_{80}$). A single 50-episode evaluation has a 95\% Wilson confidence interval (CI) of about $\pm$13~pp at 50\% success and $\pm$11~pp at 80\%. Each online configuration was trained with one seed, so we treat \emph{tasks} as replicates: following~\cite{agarwal2021precipice}, we report 95\% CIs from a paired bootstrap over tasks (20\,000 resamples) and two-sided Wilcoxon signed-rank tests~\cite{wilcoxon1945}; with seven tasks the smallest attainable $p$ is 0.016, meaning one configuration won on every task. Offline results are mean $\pm$ s.d.\ over three seeds, and real-world results use 95\% Wilson CIs and two-sided Fisher exact tests.

\emph{Settings.} We use $N{=}100$ parallel environments, $96{\times}96$ camera and tactile images, $K{=}100$ denoising steps of which the last $K'{=}5$ are fine-tuned, an MLP denoiser (1024 units, 7 layers), action chunks of $H{=}16$ with 8 executed steps, $\gamma{=}0.999$, and one NVIDIA A30 GPU. DPPO uses clip $\epsilon{=}0.01$, GAE $\lambda{=}0.95$, and actor/critic learning rates of $10^{-5}$/$10^{-3}$; IDQL uses expectile 0.7, target update rate 0.005, temperature 16, $M{=}16$ candidates, and learning rates of $10^{-4}$/$3{\times}10^{-4}$. Section~\ref{sec:scaling} motivates the number of environments and the image size.

\section{Results}
\subsection{Online Refinement Across Tactile Representations}
\begin{figure*}[t]
\centering
\includegraphics[width=\textwidth]{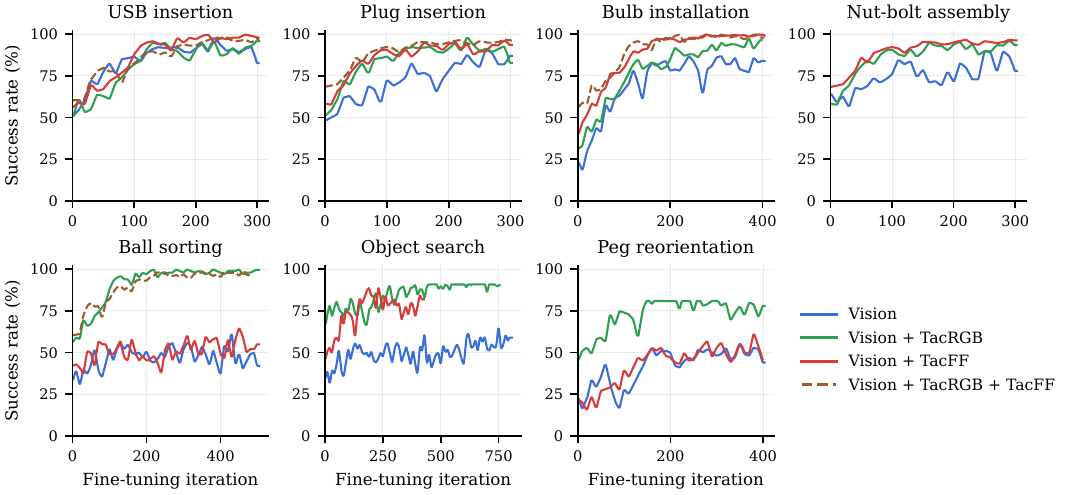}
\caption{Success rate during online DPPO refinement for each task and sensing configuration ($N{=}100$ parallel environments). Iteration~0 corresponds to the imitation-pre-trained policy. The \VF{} run on object search was stopped at iteration 427.}
\label{fig:curves}
\end{figure*}

Fig.~\ref{fig:curves} shows the learning curves and Table~\ref{tab:main} the initial and final success.

\begin{table*}[t]
\centering
\caption{Success Rate (\%) Before (Init.) and After (Final) Online DPPO Refinement. Best Final Result per Task in Bold.}
\label{tab:main}
\setlength{\tabcolsep}{5pt}
\begin{tabular}{@{}lcccccccccccc@{}}
\toprule
& \multicolumn{3}{c}{Vision (V)} & \multicolumn{3}{c}{\VR} & \multicolumn{3}{c}{\VF} & \multicolumn{3}{c}{\VRF} \\
\cmidrule(lr){2-4}\cmidrule(lr){5-7}\cmidrule(lr){8-10}\cmidrule(l){11-13}
Task & Init. & Final & $T_{80}$ & Init. & Final & $T_{80}$ & Init. & Final & $T_{80}$ & Init. & Final & $T_{80}$ \\
\midrule
USB insertion       & 52 & 89 & 56  & 53 & 93 & 94  & 57 & \textbf{99} & 89  & 60 & 96 & 93 \\
Plug insertion      & 49 & 84 & 205 & 52 & 89 & 56  & 58 & 94 & 48  & 69 & \textbf{96} & 42 \\
Bulb installation   & 22 & 82 & 156 & 32 & 95 & 117 & 42 & \textbf{99} & 100 & 57 & \textbf{99} & 89 \\
Nut--bolt assembly  & 63 & 85 & 105 & 58 & 94 & 49  & 69 & \textbf{96} & 43  & -- & -- & -- \\
Ball sorting (dim)  & 36 & 45 & --  & 58 & \textbf{98} & 88  & 43 & 54 & --  & 61 & 97 & 93 \\
Object search       & 37 & 57 & --  & 71 & \textbf{90} & 108 & 47 & 80$^\dagger$ & 148 & -- & -- & -- \\
Peg reorientation   & 21 & 49 & --  & 47 & \textbf{77} & 149 & 21 & 53 & --  & -- & -- & -- \\
\midrule
Mean (7 tasks)      & 40 & 70 & & 53 & \textbf{91} & & 48 & 82 & & & & \\
Mean (4 tasks with \VRF) & 40 & 75 & & 48 & 94 & & 50 & 87 & & 62 & \textbf{97} & \\
\bottomrule
\end{tabular}
\par\vspace{2pt}\parbox{0.98\textwidth}{\footnotesize $T_{80}$: fine-tuning iterations until the 15-iteration moving average first reaches 80\%; ``--'' means not reached or not evaluated. $^\dagger$Run stopped at iteration 427; final value is the mean over its last 10\% of iterations. A single 50-episode evaluation has a 95\% CI of about $\pm$11--13~pp at 50--80\% success; cross-task statistics are given in the text.}
\end{table*}

\emph{Refinement improves every configuration, but touch raises the ceiling.} Final success exceeded initial success in all 25 runs. Averaged over the seven tasks, vision-only policies improved from 40\% to 70\%, \VR{} from 53\% to 91\%, and \VF{} from 48\% to 82\%. On every task the best final result used a tactile representation, and the gains were concentrated in the last stage of learning: tactile-conditioned policies continued to approach 100\% after vision-only policies plateaued (Fig.~\ref{fig:curves}).

\emph{The tactile advantage is statistically robust across tasks.} Paired over the seven tasks, \VR{} exceeded vision only by 20.6~pp (95\% CI [9.4, 33.6]) and \VF{} by 11.8~pp ([8.0, 16.3]); each won on all seven tasks (Wilcoxon $p=0.016$). Mean final success was 70\% [57, 82] for V, 91\% [86, 95] for \VR{}, and 82\% [67, 95] for \VF{}. The difference between the two tactile representations was not significant ($+8.8$~pp, CI $[-2.6, 22.9]$, $p=0.58$; \VR{} won three tasks, \VF{} four): neither is better overall, and the right choice depends on the task (Sec.~\ref{sec:representation}). On the four tasks with all configurations, fusion exceeded vision only by $+21.8$~pp (CI [9.3, 42.0]) and \VR{} by $+3.2$~pp ([0.2, 5.8]).

\emph{Refinement turns touch into an advantage on vision-dominant insertion.} The pre-trained policies reproduce ManiFeel's imitation-learning observation. On USB and plug insertion, adding TacRGB changed initial success by only 1--3 percentage points (pp), closely matching ManiFeel's supervised diffusion-policy results (USB 51.1\% vs.\ 51.4\%; plug 52.3\% vs.\ 55.1\%~\cite{luu2025manifeel}). After refinement, the tactile policies were clearly better: USB 93--99\% vs.\ 89\%, plug 89--96\% vs.\ 84\%. In bulb installation, vision-only success oscillated between 65\% and 87\% late in training, while \VF{} reached 99\% and stayed above 95\%. The tactile signal carried useful information that behavior cloning did not exploit but reward-driven refinement did.

\emph{Tactile policies often learn faster:} \VF{} reached 80\% in 48 iterations on plug insertion versus 205 for vision, and in 43 vs.\ 105 on nut--bolt assembly; on USB insertion, vision crossed 80\% first but plateaued lower.

\subsection{Which Tactile Representation for Which Task?}\label{sec:representation}

For the \emph{force-regulated} tasks (USB and plug insertion, bulb installation, nut--bolt assembly), TacFF was the best or joint-best single representation (94--99\%, Table~\ref{tab:main}). These tasks are governed by contact loads during alignment and thread engagement, which the force field encodes explicitly, in line with the advantage of tactile flow over raw images for RL insertion~\cite{dong2021tactilerl}.

For the \emph{property- and geometry-dependent} tasks, TacRGB dominated. In ball sorting, \VR{} reached 98\% while \VF{} reached 54\%, only 9~pp above vision. We attribute this to the information each representation preserves: the dimpled surface of the golf ball produces a distinctive indentation pattern in the tactile image, whereas the coarse force field under a light grasp is similar for both balls. The same holds for peg reorientation, where the edge orientation of the peg imprint in TacRGB reveals the in-hand pose (77\% vs.\ 53\% for TacFF). Object search, which requires detecting contact with an unseen object, benefited from both (90\% and 80\%).

In nut--bolt assembly, both representations reached 80\% in under 50 iterations versus 105 for vision, as thread engagement produces both a distinctive contact patch and a rotating shear pattern; in object search, the tactile image also gave the best starting point (71\%).

Ball sorting also shows the limit of refinement: vision-only and \VF{} policies gained only 9 and 12~pp and stayed near the 50\% of choosing between two balls blindly. RL can improve how a policy uses its observations but cannot create missing information.

\emph{Fusion.} Combining both representations (\VRF{}) gave the highest pre-trained success on all four tasks where it was evaluated (mean 62\% vs.\ 48--50\% for single representations) and the fastest $T_{80}$ on plug and bulb. After refinement it matched the best single representation (mean 97\%, within 3~pp of the best on each task). Fusion is therefore a robust default when the dominant information need is unknown, at the cost of a second encoder.

\emph{Pre-trained versus refined.} Final and pre-trained success were correlated across the 25 runs (Spearman $\rho=0.58$, $p=0.002$), but the improvement itself was not ($\rho=-0.13$, $p=0.55$; gains 9--63~pp). The best pre-trained configuration was best, or within 3~pp of the best, after refinement on every task, so pre-trained success is a reasonable first screen, although it understates the tactile advantage (13 vs.\ 21~pp for \VR{} over vision on average).

\subsection{Effect of Parallelism and Image Resolution}\label{sec:scaling}
\begin{figure}[t]
\centering
\includegraphics[width=\columnwidth]{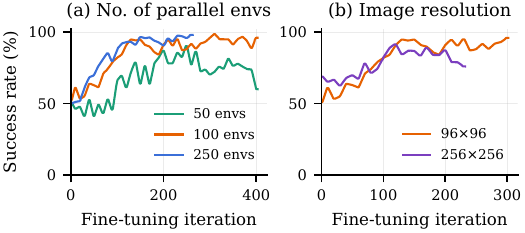}
\caption{Refinement sensitivity on peg-in-hole insertion (state + wrist camera). (a) Number of parallel environments. (b) Wrist-image resolution with 100 environments; the $256{\times}256$ run was stopped at iteration 232.}
\label{fig:scaling}
\end{figure}

Fig.~\ref{fig:scaling}(a) varies the number of parallel environments on peg-in-hole insertion with state and wrist-camera observations. With 50 environments, success peaked near 88\% and degraded to 72\%; 100 reached 94\%, and 250 reached 97\% and crossed 80\% after 68 rather than 94 iterations. We used 100 environments as a compromise with GPU memory, which grows with the number of rendered tactile and camera images. Higher resolution did not help (Fig.~\ref{fig:scaling}(b)): the $256{\times}256$ policy started higher (69\% vs.\ 53\%) but peaked near 91\% and fell to 78\%, while the $96{\times}96$ policy improved steadily to 93\%. Larger inputs enlarge the set of parameters adapted by noisy policy gradients and are costlier to render in parallel.

\subsection{Offline Refinement with IDQL}
\begin{figure}[t]
\centering
\includegraphics[width=\columnwidth]{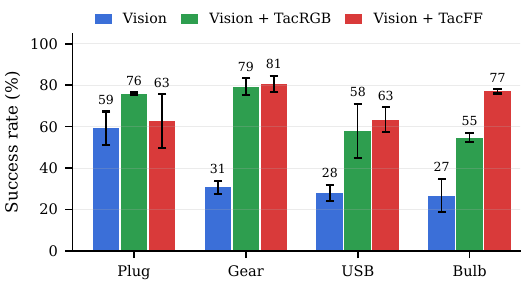}
\caption{Offline refinement with IDQL (mean $\pm$ s.d. over three seeds, $n=3$). Bulb installation is evaluated with a maximum episode length of 1200 steps.}
\label{fig:idql}
\end{figure}

Fig.~\ref{fig:idql} reports IDQL on four tasks. On the three insertion tasks, tactile input raised success substantially: gear insertion from 31\% (vision) to 79\% (TacRGB) and 81\% (TacFF); USB from 28\% to 58\% and 63\%; plug from 59\% to 76\% and 63\%. Averaged over the three insertion tasks, success rose from 39\% to 71\% with TacRGB and 69\% with TacFF. Because no new interaction is collected, these gains come from the critic re-weighting actions that the tactile-conditioned behavior model already proposes.

On bulb installation (episodes up to 1200 steps), \VR{} reached $54.7\pm2.3\%$ and \VF{} $77\pm1\%$ versus $27\pm8\%$ for vision; as online, the force field gave the larger gain, since it encodes the torsional shear of thread engagement.

\emph{Online versus offline.} On the three tasks studied with both, online refinement reached 13--61~pp higher success; the comparison is not budget-matched, so the gap mainly reflects the value of interaction. In both, every tactile configuration beat vision only, so the benefit of touch is not an artifact of one algorithm.

\subsection{Real-World Validation of Offline Refinement}
\label{sec:real}
\begin{figure*}[t]
\centering
\includegraphics[width=0.94\textwidth]{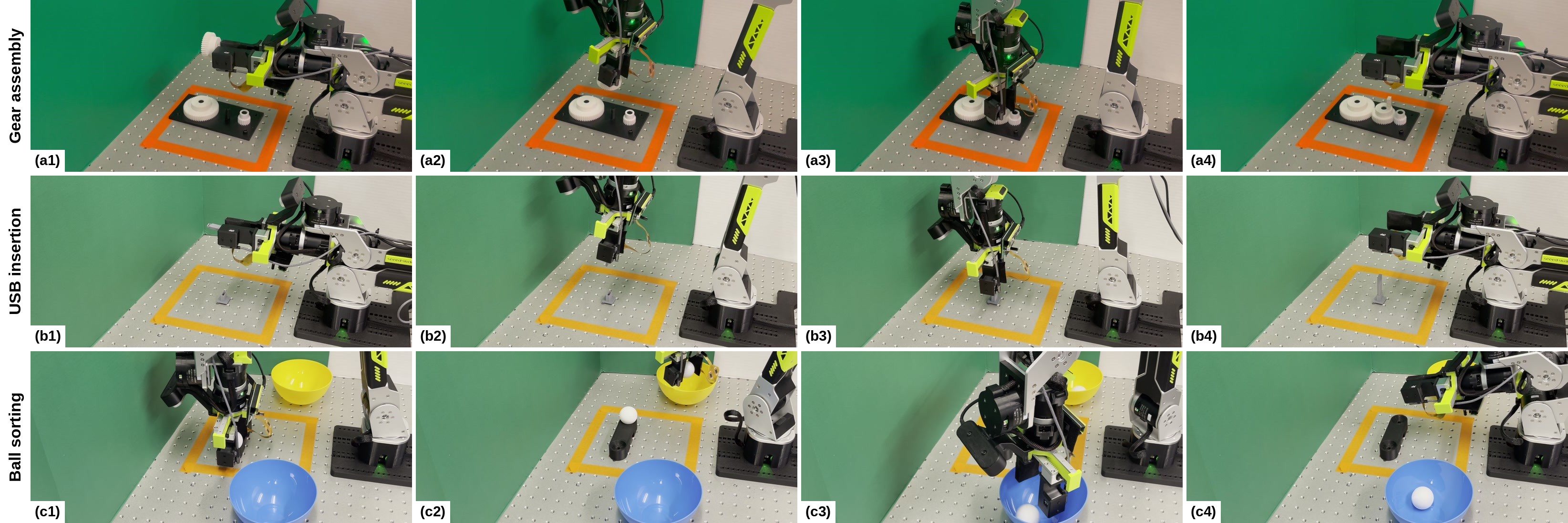}
\caption{Real-world experimental setup. A Seeed Studio reBot six-axis arm with a parallel gripper carries a GelSight Mini sensor on one finger and a wrist-mounted Intel RealSense camera; all tasks are performed on an optical table, with the task area marked by tape. (a)~Gear assembly: a fixed plate holds two meshing gears and an empty shaft, and the gripper starts with the third gear in hand. (b)~USB insertion: the gripper starts with a USB plug, and a USB socket is fixed in the workspace. (c)~Ball sorting: a golf ball and a table-tennis ball rest on a holder, with a yellow and a blue target bowl. Each row shows frames from one trial, from the start pose (left) to task completion (right).}
\label{fig:real}
\end{figure*}

To test whether the offline findings transfer to hardware, we evaluated IDQL-refined policies on a physical Seeed Studio reBot Arm B601-RS six-axis arm with a parallel gripper carrying a GelSight Mini sensor (Fig.~\ref{fig:real}). Online DPPO was not run on hardware, because on-policy exploration is slow and risks damaging the sensor gel.

\emph{Setup.} A wrist-mounted Intel RealSense camera provides the $96{\times}96$ RGB observation, together with the 7-D end-effector pose. TacRGB is the GelSight Mini image resized to $96{\times}96$; TacFF is estimated by tracking the sensor's markers with optical flow and resampled to the $3{\times}10{\times}14$ format used in simulation. For each task and configuration, the behavior policy and critics were trained on 50 teleoperated demonstrations with the simulation IDQL settings. Each policy was evaluated over 30 trials with randomized initial poses; a trial succeeds if, within 60~s, the USB plug is fully inserted, the gear is seated on its shaft between the two meshing gears, or both balls are placed in their correct bowls.

\begin{table}[t]
\centering
\caption{Real-World Success Rate (\%) of IDQL-Refined Policies With 95\% Wilson Confidence Intervals (30 Trials per Entry)}
\label{tab:real}
\setlength{\tabcolsep}{4pt}
\setlength{\tabcolsep}{2.5pt}
\begin{tabular}{@{}lcccc@{}}
\toprule
Task & V & \VR & \VF & \VRF \\
\midrule
Gear assembly  & 40 [25, 58] & 53 [36, 70] & 67 [49, 81] & \textbf{90} [74, 97] \\
USB insertion  & 50 [33, 67] & 70 [52, 83] & 77 [59, 88] & \textbf{97} [83, 99] \\
Ball sorting   & 37 [22, 54] & 60 [42, 75] & 87 [70, 95] & \textbf{97} [83, 99] \\
\midrule
Mean (90 trials) & 42 [33, 53] & 61 [51, 71] & 77 [67, 84] & \textbf{94} [88, 98] \\
\bottomrule
\end{tabular}
\par\vspace{2pt}\parbox{0.98\columnwidth}{\footnotesize Successful trials (V / \VR{} / \VF{} / \VRF{}): gear 12/16/20/27, USB 15/21/23/29, ball sorting 11/18/26/29, each out of 30. Ball sorting was not part of the simulated offline study; it is included on hardware to test a property-dependent task.}
\end{table}

\emph{Results.} On all three tasks (Table~\ref{tab:real}), success increased from vision only to a single tactile representation to their fusion: averaged over the 90 trials per configuration, vision only succeeded in 42\%, \VR{} in 61\%, \VF{} in 77\%, and \VRF{} in 94\%. The fused policy was significantly better than vision only on every task (two-sided Fisher exact test, $p<0.001$) and better than \VR{} on every task ($p\le0.012$); against \VF{} the difference was borderline on gear assembly and USB insertion ($p=0.057$ and $0.052$) and not significant on ball sorting ($p=0.35$), where \VF{} already reached 87\%. On the force-regulated tasks, the ordering reproduces simulation: the force field was the stronger single representation (gear 67\% vs.\ 53\%, USB 77\% vs.\ 70\%), although with 30 trials neither difference is significant.

Ball sorting departs from simulation. In simulation, the tactile image was decisive (98\% vs.\ 54\% for \VF{}), whereas on hardware \VF{} outperformed \VR{} (87\% vs.\ 60\%, $p=0.039$). We attribute this to the physical objects: the hollow table-tennis ball is much lighter and more compliant than the solid golf ball, so the two produce clearly different load and shear patterns at grasp, which the marker-based force field captures directly. The simulated balls are rigid and differ mainly in surface geometry, which only the image encodes, whereas the real dimple texture is subtle at $96{\times}96$. The representation should therefore follow the physical property that distinguishes the objects, and fusion, which covers both, was the most reliable on every real task.

\section{Discussion}\label{sec:discussion}
\subsection{Why Does Refinement Unlock Touch?}
Three explanations are consistent with the results, although our experiments do not isolate them. Behavior cloning minimizes action-prediction error, which camera and proprioceptive features already reduce during the approach phase that dominates each trajectory, whereas reward is decided during contact. Imitation policies also drift into rarely demonstrated states such as misaligned or jammed contacts~\cite{ross2011dagger}, where the image changes little but the tactile signal changes sharply, and on-policy refinement collects data exactly there. Finally, DPPO explores by perturbing the pre-trained denoising chain~\cite{ren2025dppo}, favoring fine corrections of contact behavior. For deployment, this suggests screening configurations by pre-trained success, refining the best in a parallel tactile simulator, and adapting on hardware with offline refinement from a small set of real rollouts, as in Sec.~\ref{sec:real}.

\subsection{Design Guidelines for Learning-Enabled Grippers}
\begin{enumerate}
\item \emph{Match the representation to the information need:} the force field for force-regulated insertion, screwing, and fastening, and for objects that differ in stiffness or mass; the tactile image for objects that differ in texture or shape.
\item \emph{Fuse when the need is unknown:} TacRGB+TacFF matched the best single representation in simulation and was the most reliable on every real task.
\item \emph{Judge tactile sensing after refinement:} imitation-only comparisons can understate the value of touch on vision-dominant tasks.
\item \emph{Mind the computation:} the force field holds 420 values per sensor versus 27\,648 for a $96{\times}96$ image and can be computed near the gripper, permitting lighter policies and lower latency; small images also let more parallel environments fit on one GPU.
\end{enumerate}

\subsection{Limitations}
Online refinement was studied only in simulation, and the real-world experiments covered offline refinement on three tasks; TacSL policies have transferred zero-shot to hardware~\cite{akinola2025tacsl}, but hardware validation of online refinement remains the main next step. Online curves come from one seed per configuration, so differences of a few points between tactile configurations should not be over-interpreted, whereas the 10--53~pp gaps to vision only are large relative to evaluation noise. We used one encoder family, pre-trained tactile encoders~\cite{zhao2024t3,higuera2024sparsh} may change the standing of TacRGB, and \VRF{} was evaluated on four of seven tasks. Transfer must also handle elastomer wear and sensor-to-sensor variation, e.g., via sensor randomization~\cite{tobin2017domain}.

\section{Conclusion}
We studied RL refinement of visuotactile diffusion policies on seven contact-rich tasks with four sensing configurations. Online DPPO improved every policy, but tactile policies consistently reached higher success, including on insertion tasks where touch gave little benefit under imitation alone. The best representation depended on the task: force fields for force-regulated assembly and screwing, tactile images for property- and geometry-dependent tasks, and their fusion as a robust default. Offline IDQL confirmed the benefit of touch, with force fields again giving the largest gain on bulb installation (77\% vs.\ 27\%), and on real-world gear assembly, USB insertion, and ball sorting, fused tactile sensing raised mean success from 42\% to 94\%. On hardware the force field also led on ball sorting, where the balls differ in stiffness and mass. Future work will validate online refinement on hardware and study phase-adaptive tactile fusion and pre-trained tactile encoders.

\section*{ACKNOWLEDGMENT}
This work was supported in part by the National Science Foundation under Award No.~2423068. The authors gratefully acknowledge this support for providing the robotic platforms and GPU computing resources used in this work.


\end{document}